\documentclass[sigconf, balance=false]{acmart}
\AtBeginDocument{%
  }

\usepackage{listings}
\usepackage{enumitem}
\usepackage{algorithm}
\usepackage{algorithmic}
\usepackage{multirow}
\usepackage{makecell}
\usepackage{subcaption}
\usepackage{tabularx}
\usepackage{pifont}
\usepackage{colortbl}
\copyrightyear{2027}
\acmYear{2027}
\setcopyright{cc}
\setcctype{by}
\acmConference[KDD 2027] {Proceedings of the 33rd ACM SIGKDD Conference on Knowledge Discovery and Data Mining V.1}{August 1--5, 2027}{San Jose, CA, USA.}
\acmBooktitle{Proceedings of the 33rd ACM SIGKDD Conference on Knowledge Discovery and Data Mining V.1 (KDD 2027), August 1--5, 2027, San Jose, CA, USA}
\acmISBN{979-8-4007-3134-1/2027/08}
\acmDOI{10.1145/3862868.3871236}

\begin{document}

%%
%% The "title" command has an optional parameter,
%% allowing the author to define a "short title" to be used in page headers.
\title{Physics-Informed Fine-Grained Alignment for Structure Elucidation in Mass Spectrometry}

%%
%% The "author" command and its associated commands are used to define
%% the authors and their affiliations.
%% Of note is the shared affiliation of the first two authors, and the
%% "authornote" and "authornotemark" commands
%% used to denote shared contribution to the research.
\author{Wentao Wei}
% \authornote{Both authors contributed equally to this research.}
\orcid{0009-0002-4314-8550}
\email{weiwt8@mail2.sysu.edu.cn}
\affiliation{%
  \institution{Sun Yat-sen University}
  \city{Guangzhou}
  % \state{Guangdong}
  \country{China}
}

\author{Xichen Sun}
\email{sunxch7@mail2.sysu.edu.cn}
\orcid{0009-0001-8653-9327}
\affiliation{%
  \institution{Sun Yat-sen University}
  \city{Guangzhou}
  \country{China}}

\author{Xinye Yang}
\email{yangxy393@mail2.sysu.edu.cn}
\orcid{0009-0003-7855-832X}
\affiliation{%
  \institution{Sun Yat-sen University}
  \city{Guangzhou}
  \country{China}}

\author{Yu Wang}
\email{wangy20@pcl.ac.cn}
\orcid{0000-0003-4976-9366}
\affiliation{%
  \institution{Peng Cheng Laboratory}
  \city{Shenzhen}
  \country{China}}

\author{Jiahua Rao}
\authornote{Corresponding authors.}
\orcid{0000-0002-6840-8198}
\email{raojh7@mail.sysu.edu.cn}
\affiliation{%
  \institution{Sun Yat-sen University}
  \city{Guangzhou}
  \country{China}}

\author{Yuedong Yang}
\authornotemark[1]
\orcid{0000-0002-6782-2813}
\email{yangyd25@mail.sysu.edu.cn}
\affiliation{%
  \institution{Sun Yat-sen University}
  \city{Guangzhou}
  \country{China}}

%%
%% By default, the full list of authors will be used in the page
%% headers. Often, this list is too long, and will overlap
%% other information printed in the page headers. This command allows
%% the author to define a more concise list
%% of authors' names for this purpose.
\renewcommand{\shortauthors}{Wentao Wei et al.}

%%
%% The abstract is a short summary of the work to be presented in the
%% article.
\begin{abstract}
High-throughput structure elucidation via tandem mass spectrometry (MS/MS) is a prerequisite for deciphering complex biological systems. Despite the promise of contrastive learning, existing methods operate predominantly at a coarse-grained global level. This limitation engenders a fundamental granularity mismatch, where the absence of physical fragmentation guidance obscures the causal dependencies between spectral peaks and molecular substructures. To bridge this gap, we propose Physics-Informed Fine-Grained Alignment (PiFA), a unified framework that synergizes topological semantics with fragmentation logic. Specifically, PiFA explicitly disentangles associations between spectral peaks and local cleavage substructures by reconstructing Peak-Fragment Associations. To anchor this reconstruction in chemical reality, we leverage a physics-based simulator to derive explicit peak--fragment relationships and integrate them as a Physically-Grounded Inductive Bias, which softly guides attention alignment toward chemically valid dissociation and mitigates spurious correlations. Crucially, this prior is used only during training; and since we treat it as weak, corrigible supervision rather than ground truth, PiFA degrades gracefully rather than catastrophically when the prior is noisy, incomplete, or absent. Empirical results on the MassSpecGym benchmark demonstrate state-of-the-art performance, and controlled ablations confirm that the gains stem from fine-grained alignment itself rather than added supervision or model capacity. 
Its extension to peptide identification demonstrates its applicability across distinct molecular representations and fragmentation patterns within MS/MS.
% Its extension to peptide identification points to its potential as a cross-domain alignment solution.
\end{abstract}

%%
%% The code below is generated by the tool at http://dl.acm.org/ccs.cfm.
%% Please copy and paste the code instead of the example below.
%%


% \ccsdesc[300]{Applied computing~Metabolomics}
% \ccsdesc[300]{Applied computing~Molecular structural biology}

% \ccsdesc[300]{Do Not Use This Code~Generate the Correct Terms for Your Paper}
% \ccsdesc{Do Not Use This Code~Generate the Correct Terms for Your Paper}
% \ccsdesc[100]{Do Not Use This Code~Generate the Correct Terms for Your Paper}

%%
%% Keywords. The author(s) should pick words that accurately describe
%% the work being presented. Separate the keywords with commas.
%% A "teaser" image appears between the author and affiliation
%% information and the body of the document, and typically spans the
%% page.
% \begin{teaserfigure}
%  \includegraphics[width=\textwidth]{sampleteaser}
%   \caption{Seattle Mariners at Spring Training, 2010.}
%   \Description{Enjoying the baseball game from the third-base
%   seats. Ichiro Suzuki preparing to bat.}
%   \label{fig:teaser}
% \end{teaserfigure}

% \received{20 February 2007}
% \received[revised]{12 March 2009}
% \received[accepted]{5 June 2009}

%%
%% This command processes the author and affiliation and title
%% information and builds the first part of the formatted document.
\maketitle

\begin{figure}[t]
  \centering
   \includegraphics[width=0.98\linewidth]{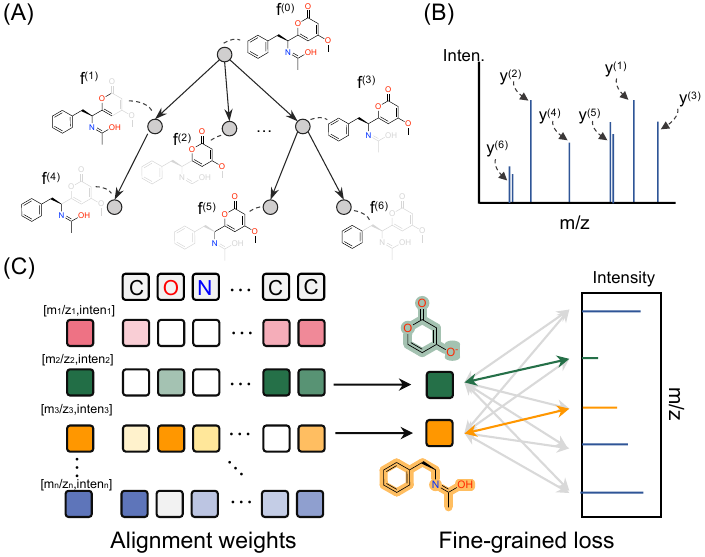}
   \caption{Illustration of the hierarchical molecular fragmentation process (A), corresponding spectrum peaks (B), and the Fine-Grained Peak-Fragment Alignment (C).}
   \label{fig:intro}
\end{figure}

\section{Introduction}
Spanning critical domains across clinical metabolomics, environmental surveillance, and natural product discovery, small-molecule identification via tandem mass spectrometry (MS/MS) constitutes a cornerstone of modern chemical analysis \cite{wishart2016emerging, wang2016sharing}. Fundamentally, this process transforms molecular topology into spectral signals through a stochastic degradation mechanism \cite{duhrkop2019sirius}. Upon collision-induced dissociation (CID) or higher-energy collisional dissociation (HCD), a precursor ion absorbs kinetic energy, triggering a cascade of bond cleavages and structural rearrangements determined by its internal chemical stability~\cite{shukla2000tandem}. The resulting ensemble of charged fragments is recorded as a mass spectrum, a high-dimensional histogram of mass-to-charge ($m/z$) ratios versus intensities. Interpreting these spectral fingerprints constitutes a formidable inverse problem, which is complicated by the stochastic nature of dissociation pathways and the immense size of chemical search space~\cite{duhrkop2015searching, kind2007seven}.

Inherently, this inverse reconstruction is ill-posed due to the non-deterministic, many-to-many mapping between spectral peaks and molecular substructures.
To navigate this ambiguity, traditional approaches~\cite{nguyen2019recent, wolf2010silico, magma} such as MetFrag~\cite{wolf2010silico} and MAGMa~\cite{magma}, relied on combinatorial fragmentation simulations. While offering valuable physical interpretability, these methods depend heavily on explicit, predefined rules. This dependence inherently restricts their capacity to model complex, stochastic rearrangements and limits their scalability when applied to the exponentially growing volume of modern spectral datasets.

The advent of deep learning introduced alternative strategies to surmount these scalability barriers. Forward predictors~\cite{murphy2023efficiently, young2024tandem, young2024fragnnet, goldman2024generating} are proposed to learn molecule fragmentation and predict the resultant mass spectrum, but remain strictly bound to closed-world libraries, while generative models~\cite{bohde2025diffms} enable open-world discovery but frequently hallucinate chemically invalid structures.
Consequently, contrastive retrieval~\cite{chen2024cmssp, kalia2025jestr} has emerged as a promising direction, aligning molecules and spectra within a shared metric space. However, most existing frameworks treat this alignment as a coarse-grained, global matching problem. By mapping holistic representations, they decouple spectral peaks from their causal substructures, overlooking the fine-grained physical reality that specific peaks are direct manifestations of local bond cleavages. This lack of explicit grounding causes global embeddings to rely on macroscopic properties, failing to distinguish structural isomers or candidates with similar scaffolds.

Thus, current methodologies fail to effectively synergize physical knowledge with cross-scale, fine-grained alignment. Existing models cannot resolve the causal dependencies between specific spectral peaks and their corresponding molecular subgraphs, largely due to a failure to ground learned representations in the physical mechanics of dissociation. This limitation manifests as a critical inability to distinguish structural isomers or candidates with highly similar scaffolds. This limitation, in turn, reflects a broader data-mining problem—learning
fine-grained cross-modal alignment from many-to-many correspondences under weak,
imperfect supervision. As illustrated in Figure~\ref{fig:intro}, addressing it requires a physically grounded framework that integrates fragmentation constraints with cross-scale, fine-grained contrastive alignment, ensuring that retrieval is driven by the precise alignment of individual spectral peaks to specific molecular graph motifs.

To this end, we propose \textbf{P}hysics-\textbf{I}nformed \textbf{F}ine-Grained \textbf{A}lignment (\textbf{PiFA}), a unified framework designed to synergize coarse-grained topological semantics with physically grounded fragmentation patterns. Unlike existing paradigms that rely on holistic embedding alignment, PiFA explicitly disentangles the fine-grained associations between individual spectral peaks and local cleavage substructures. Building on prior fine-grained cross-modal alignment, we extend local matching to the many-to-many fragmentation setting of MS/MS, resolving peak--substructure correspondences as latent assignments guided by fragment masks. Specifically, we treat spectral peaks as distinct semantic tokens to reconstruct \textit{Peak-Fragment Associations}. 
To ground this alignment in physical reality, we incorporate a Physically-Grounded Inductive Bias derived from theoretical simulations. This auxiliary signal softly guides the model's attention toward chemically valid cleavage rules rather than enforcing them, effectively mitigating spurious statistical correlations. By integrating this fine-grained physical grounding with a graph-spectrum contrastive objective, PiFA captures both macroscopic topology and microscopic fragmentation logic, significantly enhancing identification accuracy in complex chemical spaces. Notably, this prior is used only during training and is never required at inference; and since we treat it as weak, corrigible supervision rather than ground truth, PiFA benefits from reliable guidance while degrading gracefully when the simulator is noisy, incomplete, or fails on out-of-distribution structures. This paradigm is moreover simulator-agnostic, transferring beyond small-molecule chemistry to peptide identification.
Empirical validation on MassSpecGym confirms PiFA's state-of-the-art performance, surpassing leading baselines by 13.6\% and 17.0\% in mass- and formula-constrained settings, respectively. Controlled ablations confirm that these gains stem from the fine-grained alignment mechanism itself rather than from added supervision or model capacity. Ablation studies and qualitative visualizations further verify its efficacy in resolving complex structural isomers, while its extension to peptide retrieval shows that the paradigm carries over to a distinct fragmentation regime.
The contributions can be summarized as follows:
\begin{itemize}[leftmargin=*, nosep]
\item We propose Physics-Informed Fine-Grained Alignment (PiFA), a unified framework that synergizes coarse-grained topology with physically grounded fragmentation patterns, enabling robust discrimination against challenging structural decoys.
\item We introduce a fine-grained alignment objective that explicitly aligns spectral peaks to causal molecular substructures, encouraging representations to follow chemically valid dissociation rules.
\item PiFA consistently establishes state-of-the-art performance across all metrics on MassSpecGym. We further extend it to
peptide identification, showing that the paradigm carries over to a
distinct fragmentation regime beyond small-molecule chemistry.
\end{itemize}

% \section{Related Work}

% \subsection{Molecular Elucidation on Mass Spectra}
% Methodologies for molecular elucidation from tandem mass spectrometry fall into
% two paradigms: de-novo generation and database retrieval. Although generative
% models~\cite{han2025ms,wang2025madgen} such as DiffMS~\cite{bohde2025diffms} offer
% potential for open-world discovery, they are hindered by the scarcity of
% high-quality annotated spectra needed to learn chemically valid distributions.
% Retrieval-based methods thus remain the standard. To broaden coverage beyond
% spectral similarity matching against limited libraries, recent strategies employ
% forward spectral prediction to augment
% databases~\cite{wang2025neural, wei2019rapid, young2024tandem, goldman2023prefix}
% or inverse fingerprint prediction, such as MIST~\cite{goldman2023annotating}, yet
% remain limited by fixed fingerprint dimensionality or simulation overhead.
% Cross-modal contrastive learning instead aligns molecules and spectra directly at
% the embedding level. Inspired by CLIP~\cite{radford2021learning} and pioneered by
% CLERMS~\cite{guo2023contrastive}, models such as CMSSP~\cite{chen2024cmssp} and
% JESTR~\cite{kalia2025jestr} map both modalities into a shared metric space,
% enabling scalable retrieval and setting new benchmarks in molecular
% identification. Nevertheless, these approaches predominantly adopt a
% coarse-grained global alignment strategy, treating molecules and spectra as
% holistic entities while neglecting the fine-grained interactions between specific
% spectral peaks and local molecular substructures.
\section{Related Work}

\subsection{Molecular Elucidation on Mass Spectra}
Methodologies for molecular elucidation from tandem mass spectrometry fall into
two paradigms: de novo generation and database retrieval. Although generative
models~\cite{wang2025madgen,sun2026novo} such as DiffMS~\cite{bohde2025diffms} offer
potential for open-world discovery, they are hindered by the scarcity of
high-quality annotated spectra needed to learn chemically valid distributions.
Retrieval-based methods thus remain the standard. Complementing
structure-level retrieval, upstream formula-prediction methods such as
FIDDLE~\cite{hong2025fiddle} narrow the candidate space through mass-consistent
formula refinement and confidence estimation. To broaden coverage beyond
spectral similarity matching against limited libraries, recent strategies employ
forward spectral prediction to augment
databases~\cite{wang2025neural, wei2019rapid, young2024tandem, goldman2023prefix}
or inverse fingerprint prediction, such as MIST~\cite{goldman2023annotating}, yet
remain limited by fixed fingerprint dimensionality or simulation overhead.
Cross-modal contrastive learning instead aligns molecules and spectra directly at
the embedding level. Inspired by CLIP~\cite{radford2021learning} and pioneered by
CLERMS~\cite{guo2023contrastive}, models such as CMSSP~\cite{chen2024cmssp} and
JESTR~\cite{kalia2025jestr} map both modalities into a shared metric space,
enabling scalable retrieval and setting new benchmarks in molecular
identification. Nevertheless, these approaches predominantly adopt a
coarse-grained global alignment strategy, treating molecules and spectra as
holistic entities while neglecting the fine-grained interactions between specific
spectral peaks and local molecular substructures.

\subsection{Fine-Grained Alignment in CLIP Models}  
The Contrastive Language-Image Pre-training (CLIP) framework~\cite{radford2021learning} revolutionized multi-modal learning by establishing a \textit{global alignment} between holistic image and text embeddings, becoming a cornerstone for tasks ranging from zero-shot classification to cross-modal retrieval. Despite its success, global alignment often suffers from a granularity mismatch, failing to capture detailed semantic correspondences between specific local features~\cite{krojer2022image,zhong2022regionclip,parcalabescu2022valse}. To address this, fine-grained alignment has emerged as a critical objective, aiming to model interactions at the level of local semantic units. Methodologically, this is achieved either by explicitly matching image regions to textual tokens via region-aware contrastive losses~\cite{li2022grounded, yang2022vision}, or by deploying deep cross-modal encoders~\cite{rao2025multi} optimized with dense supervision tasks~\cite{zeng2021multi}. 

Inspired by the recent fine-grained alignment framework~\cite{bica2024improving}, we reformulate molecule-spectrum matching for MS/MS fragmentation. Unlike vision--language alignment with direct region--token pairs, spectral peaks arise from bond cleavages and map to molecular substructures in a many-to-many manner. PiFA therefore reconstructs fragment-level features by aggregating atom embeddings for each peak, capturing the local semantic details often overlooked by holistic embeddings. Grounding this paradigm in \textit{Physically-Grounded Inductive Bias} lets PiFA capture the physical correspondence between spectral peaks and molecular fragments. This design simultaneously boosts retrieval accuracy and ensures robust interpretability in molecular retrieval tasks based on mass spectra.

\section{Methodology}

\begin{figure*}[t]
  \centering
   \includegraphics[width=1.0\linewidth]{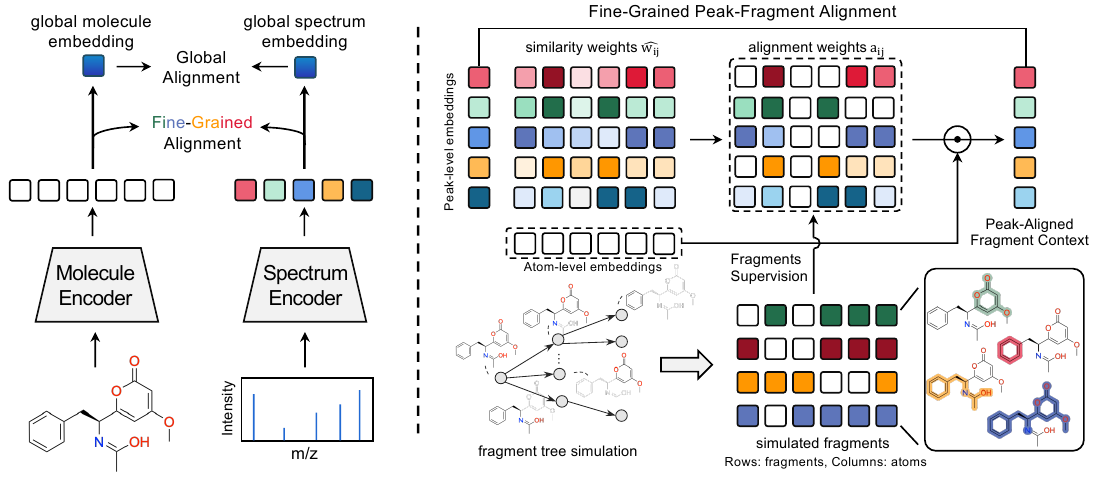}
   \caption{Overall architecture of PiFA.}
   \label{fig:model}
\end{figure*}

In this section, we present the \textbf{P}hysics-\textbf{I}nformed \textbf{F}ine-Grained \textbf{A}lignment (\textbf{PiFA}) framework, a unified architecture designed to bridge the gap between macroscopic molecular topology and microscopic fragmentation logic. The overall framework is illustrated in Figure~\ref{fig:model}.
Drawing inspiration from fine-grained visual-language~\cite{bica2024improving}, we conceptually model the mass spectrum as a sequence of discrete signal tokens (peaks) and the molecular graph as a composition of interacting structural motifs (fragments). Unlike conventional paradigms that rely solely on holistic embedding alignment, our core objective is to resolve the prevalent granularity mismatch. 
% We achieve this by explicitly modeling the causal probability that specific local substructures generate specific spectral peaks, guided by fragmentation evidence via an inductive bias.
We achieve this by explicitly modeling the alignment weights between specific local substructures and specific spectral peaks, guided by fragmentation evidence via an inductive bias.

\subsection{Preliminaries}
\label{sec:formulation}

\textbf{Molecular Retrieval Task.} We formulate the molecule identification task as a cross-modal retrieval problem. Given a query tandem mass spectrum $S$, the objective is to retrieve the ground-truth molecular structure $G_{gt}$ from a discrete candidate library $\mathcal{C}$. In practice, this candidate pool is typically pre-filtered from a large-scale database based on precursor mass or molecular formula constraints. The retrieval process aims to rank the ground truth $G_{gt}$ highest by maximizing a learned compatibility score $s(G, S)$. Specifically, the predicted structure $\hat{G}$ is obtained by:
% \begin{equation}
%     \hat{G} = \operatorname*{arg\,max}_{G \in \mathcal{C}} \, \text{sim}\left( f_M(G), f_S(S) \right),
% \end{equation}
% % \begin{equation}
% %     \hat{G} = \operatorname*{arg\,max}_{G \in \mathcal{C}} \, \text{sim}\left( f_M(G), f_S(S) \right),
% % \end{equation}
% where $f_M(\cdot)$ and $f_S(\cdot)$ denote the molecular and spectral encoders, respectively, and $\text{sim}(\cdot, \cdot)$ is the cosine similarity function.
% metric in the joint latent space.
\begin{equation}
    \hat{G} = \arg\max_{G \in \mathcal{C}}
    \operatorname{sim}(\mathbf{m}_G, \mathbf{s}_S),
\end{equation}
where $\mathbf{m}_G$ and $\mathbf{s}_S$ denote the 
global molecular and spectral embeddings, respectively, 
and $\operatorname{sim}(\cdot,\cdot)$ is the cosine 
similarity function.

\textbf{Molecule Encoder.} We represent the molecule $G$ as a graph where atoms serve as nodes. A Graph Neural Network (GNN) encoder $f_M(\cdot)$ processes $G$ to produce atom-level embeddings $\mathbf{H} = \{\mathbf{h}_1, \dots, \mathbf{h}_{N_{atoms}}\} \in \mathbb{R}^{N_{atoms} \times d}$, where $\mathbf{h}_j$ corresponds to the $j$-th atom. The global molecular representation $\overline{\mathbf{m}}$ is obtained via a readout function followed by a projection head $g_M(\cdot)$, such that $\overline{\mathbf{m}} = g_M(\text{Pool}(\mathbf{H}))$.

\textbf{Spectrum Encoder.} The mass spectrum $S$ is treated as a set of peaks, defined as the sequence $S = \{p_1, \dots, p_{N_{peaks}}\}$, where each peak $p_i = (m/z_i, I_i)$ consists of a mass-to-charge ratio and its corresponding intensity. A Transformer-based encoder $f_S(\cdot)$ processes this sequence to capture contextual peak interactions, yielding peak-level embeddings $\mathbf{Z} = \{\mathbf{z}_1, \dots, \mathbf{z}_{N_{peaks}}\} \in \mathbb{R}^{N_{peaks} \times d}$, where $\mathbf{z}_i$ corresponds to the $i$-th peak. The global spectral representation $\overline{\mathbf{s}}$ is derived from the projected output of a prepended \texttt{[CLS]} token, such that $\overline{\mathbf{s}} = g_S(f_S(S)_{\texttt{[CLS]}})$.

% \subsection{Physical Fragment Construction}
% \label{sec:physical_fragment}
% A core innovation of PiFA is the explicit incorporation of domain knowledge to guide the cross-modal learning process. Before alignment, we construct \textit{Physically-Grounded Inductive Bias}, serving as physics-inspired pseudo-labels for supervising fine-grained interactions.

% We utilize a computational fragmentation heuristic (MAGMa~\cite{magma}) to simulate the stochastic dissociation of a candidate molecule ${G}$. This process generates a set of theoretical fragments $\mathcal{F} = \{f_1, \dots, f_K\}$. 
% Crucially, for each fragment $f_k$, we derive a Fragment Mask $\mathbf{M}_k \in \{0, 1\}^{N_{atoms}}$, where $M_{kj} = 1$ indicates that atom $j$ belongs to the substructure of fragment $f_k$.
% The collection of these masks, $\mathbf{M} \in \{0, 1\}^{K \times N_{atoms}}$, serves as the physically-grounded inductive bias. Unlike vague global labels, $\mathbf{M}$ provides a fine-grained supervision signal, explicitly indicating which atomic clusters form chemically valid dissociation products.

\subsection{Physical Fragment Construction}
\label{sec:physical_fragment}
A core innovation of PiFA is the explicit incorporation of domain knowledge to guide the cross-modal learning process. Before alignment, we construct \textit{Physically-Grounded Inductive Bias}, serving as pseudo-labels for supervising fine-grained interactions.

Given a training molecule $G$, we use MAGMa~\cite{magma} to generate a hierarchical fragmentation tree via recursive bond cleavages and retain substructures matching observed spectral peaks within a mass tolerance (configuration in Appendix~\ref{magma_settings}), yielding a fragment set $\mathcal{F} = \{f_1, \dots, f_K\}$. Each fragment $f_k$ is defined as a binary Fragment Mask $\mathbf{M}_k \in \{0, 1\}^{N_{atoms}}$ over the parent molecule's atoms, where $M_{kj} = 1$ indicates that atom $j$ belongs to $f_k$. The resulting mask collection $\mathbf{M} \in \{0, 1\}^{K \times N_{atoms}}$ serves as our fine-grained supervision signal. In this construction, MAGMa's tree is used to enumerate nested atomic masks; each mask independently supervises peak--substructure alignment through the max-coverage loss (Section~3.3).

Unlike vague global labels, $\mathbf{M}$ provides a fine-grained supervision signal, explicitly indicating which atomic clusters form chemically valid dissociation products. Defined directly over each molecule's atoms rather than a fixed fragment vocabulary, $\mathbf{M}$ naturally accommodates arbitrary molecular substructures. Moreover, since physical guidance enters the model solely through these training-time binary masks, the construction is decoupled from any specific heuristic and can readily integrate alternative fragmentation methods such as MetFrag~\cite{wolf2010silico} or ICEBERG~\cite{goldman2024generating}.

\subsection{Physics-Informed Fine-Grained Alignment}
\label{sec:pg_fpa}
% To bridge the resolution gap inherent in holistic matching, 
Building upon the structured priors, PiFA establishes a fine-grained alignment paradigm that explicitly maps individual spectral peaks to causal molecular substructures. 
This paradigm shifts the model’s focus from global statistical coincidences to resolving the many-to-many ambiguity inherent in spectral data. To implement reconstruction at the most granular level, we adopt a sparse attention to anchor peaks to their constituent atoms.

\textbf{Sparse Peak-Atom Interaction.}
To resolve local correspondences, we identify the constituent atoms that manifest as individual spectral peaks $i$. We compute a similarity matrix $\hat{w}_{ij}$ via the dot product between the peak embedding $\mathbf{z}_i$ and atom embedding $\mathbf{h}_j$. To reflect the physical reality that fragments are composed of discrete, localized subsets of atoms, we enforce sparsity using a hard thresholding mechanism. We normalize the similarity to $[0, 1]$:
\begin{equation}
    \hat{w}_{ij} = \frac{\mathbf{z}_i^\top \mathbf{h}_j - \min_{k}(\mathbf{z}_i^\top \mathbf{h}_k)}{\max_{k}(\mathbf{z}_i^\top \mathbf{h}_k) - \min_{k}(\mathbf{z}_i^\top \mathbf{h}_k) + \epsilon},
\end{equation}
where $\epsilon$ is a stability term. We then apply a threshold $\sigma$ to filter out chemically irrelevant atoms and normalize the result to obtain the aligned similarity weights $a_{ij}$:
\begin{equation}
    \tilde{w}_{ij} = 
    \begin{cases} 
        \hat{w}_{ij} & \text{if } \hat{w}_{ij} > \sigma \\
        0 & \text{otherwise}
    \end{cases}, \quad
    a_{ij} = \frac{\tilde{w}_{ij}}{\sum_{r} \tilde{w}_{ir} + \epsilon}.
    \label{eq:sparse_attention}
\end{equation}
% Here, $a_{ij}$ represents the probability that atom $j$ belongs to the fragment responsible for peak $i$. The \textit{Peak-Aligned Fragment Context} $\mathbf{c}_i$ is then reconstructed as the alignment-weighted sum of atoms:
Here, $a_{ij}$ denotes the learned alignment weight between peak $i$ and atom $j$. The Peak-Aligned Fragment Context $c_i$ is then reconstructed as the alignment-weighted sum of atoms:
\begin{equation}
    \mathbf{c}_i = \sum_{j} a_{ij} \mathbf{h}_j.
\end{equation}

\textbf{Physics-Informed Fragmentation Supervision ($\mathcal{L}_{{\rm frag}}$).}
To ensure the learned peak-atom interactions correspond to simulated fragmentation patterns, we verify the predicted attention against the physical fragments.

We compute the \textit{Peak-Fragment Alignment Score} $S_{ik}$ by aggregating the attention weights over the normalized support of each fragment. This effectively measures the overlap between the peak's receptive field and the fragment's physical structure:
\begin{equation}
    S_{ik} = \sum_{j=1}^{N_{atoms}} \hat{w}_{ij} \cdot \frac{M_{kj}}{\sum_{l=1}^{N_{atoms}} M_{kl} + \epsilon}.
\end{equation}
Here, $M_{kj}/\sum_l M_{kl}$ normalizes the mask so that $S_{ik}$ is the mean alignment strength over $f_k$'s atoms. We use the pre-threshold similarity $\hat{w}_{ij}$, leaving sparsity to $\sigma$ and $\mathcal{L}_{\rm local}$.
Finally, we employ a Max-Coverage Loss to enforce that every physically detectable fragment $f_k$ is explained by its best-matching spectral peak. Writing $S_k^{\max} = \max_{i\in\{1,\dots,N_{peaks}\}} S_{ik}$ for the alignment score of $f_k$'s best-matching peak,
\begin{equation}
    \mathcal{L}_{\mathrm{frag}} = -\frac{1}{K}\sum_{k=1}^{K}
    \log\max\big(S_k^{\max},\ \epsilon\big).
\end{equation}
We clamp at $\epsilon = 10^{-8}$ rather than adding it, so an unmatched fragment contributes a bounded constant $-\log\epsilon$ and no gradient. Taking the maximum per fragment also lets isomeric fragments sharing an $m/z$ attend to the same peak. Note that Eq.~(6) maximizes over all peaks without a hard $m/z$ constraint so that peak assignments remain learnable, while Eq.~(5) rewards fragment coverage without an explicit off-fragment penalty; sparsity thresholding ($\sigma$) and the local/global contrastive objectives jointly regularize off-fragment attention.

\textbf{Fine-Grained Peak-Fragment Alignment ($\mathcal{L}_{\rm local}$).}
With the attention now structurally grounded, we align the resulting substructure representations with their spectral counterparts. The context vectors $\mathbf{C} = \{\mathbf{c}_i\}_{i=1}^{N_{peaks}}$ from Eq.~(4) give one pooled substructure per peak. To make each context distinguishable, we employ a symmetric bidirectional contrastive objective that operates \textit{intra-molecularly}, drawing negatives from the remaining peaks of the same spectrum.

\begin{table*}[t]
\centering
\caption{Spectrum-Molecule retrieval hit rate (\%) on MassSpecGym with both mass- and formula-condition. The best performing model for each metric is {\bfseries bold} and the second best is \underline{underlined}.}
\label{tab:benchmark}
\begin{tabular}{lcccccc}
\toprule
\multirow{2}{*}{Model} & \multicolumn{3}{c}{By Mass} & \multicolumn{3}{c}{By Formula} \\
\cmidrule(lr){2-4} \cmidrule(lr){5-7}
 & Hit @ 1 & Hit @ 5 & Hit @ 20 & Hit @ 1 & Hit @ 5 & Hit @ 20 \\
\midrule
Random & 0.37 & 2.01 & 8.22 & 3.06 & 11.35 & 27.74 \\
DeepSets & 1.47 & 6.21 & 19.23 & 4.42 & 14.46 & 30.76 \\
Fingerprint FFN & 2.54 & 7.59 & 24.66 & 5.09 & 14.69 & 31.97 \\
DeepSets + Fourier features & 5.24 & 12.58 & 28.21 & 6.56 & 16.46 & 33.46 \\
CMSSP & 3.85 & 5.44 & 7.71 & 3.61 & 5.66 & 8.53 \\
ESP & 10.71 & 24.84 & 42.66 & 11.05 & 27.42 & 52.20 \\
MIST & 14.64 & 34.87 & 59.15 & 9.57 & 22.11 & 41.12 \\
JESTR & \underline{15.13} & \underline{36.75} & \underline{60.32} & \underline{11.85} & \underline{32.95} &  61.46 \\
\midrule
\rowcolor[gray]{0.9}CLIP-baseline & 14.26 & 33.37 & 58.62 & 11.26 & 32.73 & \underline{64.01} \\
\midrule
% PiFA
% & $\mathbf{17.41 \pm 0.22}$
% & $\mathbf{38.49 \pm 0.25}$
% & $\mathbf{61.69 \pm 1.45}$
% & $\mathbf{13.51 \pm 0.32}$
% & $\mathbf{35.88 \pm 0.77}$
% & $\mathbf{65.31 \pm 1.14}$ \\
PiFA & \textbf{17.19} & \textbf{38.29} & \textbf{61.19} & \textbf{13.87} & \textbf{35.00} & \textbf{64.29} \\
\bottomrule
\end{tabular}
\end{table*}

\begin{figure*}[t]
  \centering
   \includegraphics[width=0.85\linewidth]{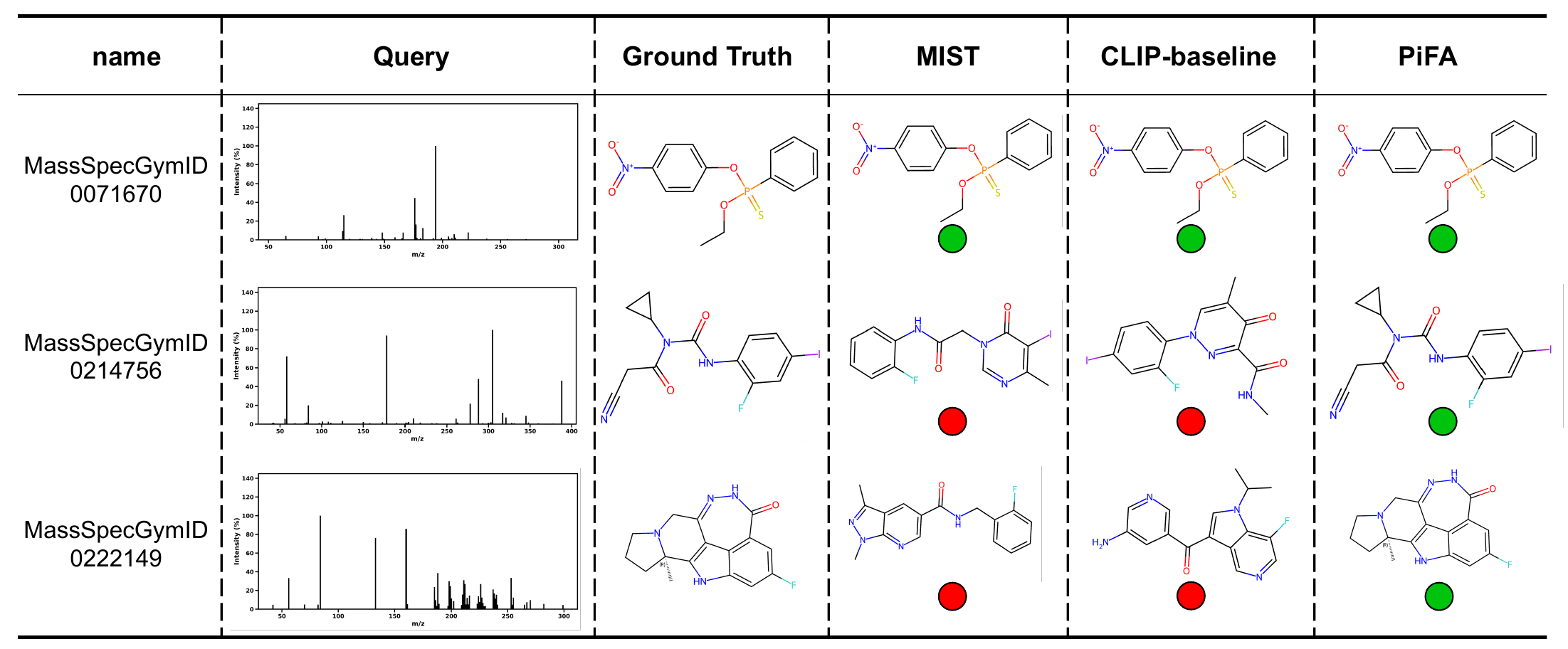}
   \caption{Case study on molecular retrieval task.}
   \label{fig:cases}
\end{figure*}

First, the Peak-to-Fragment loss $\mathcal{L}_{P \to F}$ ensures that each spectral peak $i$ retrieves its own pooled substructure among all contexts in the spectrum (normalizing over fragment contexts $k$):
\begin{equation}
    \mathcal{L}_{P \to F} = -\frac{1}{N_{peaks}} \sum_{i} \log \frac{\exp(\mathbf{z}_i \cdot \mathbf{c}_i / \tau)}{\sum_{k}   \exp(\mathbf{z}_i \cdot \mathbf{c}_k / \tau)}.
\end{equation}
Conversely, the Fragment-to-Peak loss $\mathcal{L}_{F \to P}$ ensures that each pooled context $\mathbf{c}_i$ is correctly mapped back to its originating spectral signal (normalizing over peaks $k$):
\begin{equation}
    \mathcal{L}_{F \to P} = -\frac{1}{N_{peaks}} \sum_{i} \log \frac{\exp(\mathbf{c}_i \cdot \mathbf{z}_i / \tau)}{\sum_{k}  \exp(\mathbf{c}_i \cdot \mathbf{z}_k / \tau)}.
\end{equation}
where $\tau$ is the local temperature. The final local alignment objective is the symmetric average:
\begin{equation}
    \mathcal{L}_{\rm local} = \frac{1}{2} \left( \mathcal{L}_{P \to F} + \mathcal{L}_{F \to P} \right).
\end{equation}

% \subsection{Total Objective}
\subsection{Cross-scale Global Alignment}
\label{sec:global}
While the fine-grained alignment module provides high-resolution structural
verification, focusing solely on local substructures may overlook the
macroscopic topology of the molecule. Robust retrieval therefore also demands
a scaffold-level perspective that situates each local match within the
molecule as a whole.

To complement the fine-grained objectives, we enforce a coarse-grained
alignment between the holistic representations $\overline{\mathbf{m}}$ and
$\overline{\mathbf{s}}$ defined in Section~\ref{sec:formulation}. Given a
mini-batch $\mathcal{B} = \{(G_a, S_a)\}_{a=1}^{B}$ of matched
spectrum--molecule pairs, we adopt a symmetric InfoNCE objective in which the
remaining $B-1$ entries serve as negatives in both directions:
\begin{equation}
    \begin{split}
        \mathcal{L}_{\rm global} = - \frac{1}{2B} \sum_{a=1}^{B} \bigg( &
        \log \frac{e^{\text{sim}(\overline{\mathbf{s}}_a, \overline{\mathbf{m}}_a)/\tau_g}}{\sum_{b=1}^{B} e^{\text{sim}(\overline{\mathbf{s}}_a, \overline{\mathbf{m}}_b)/\tau_g}} \\
        & + \log \frac{e^{\text{sim}(\overline{\mathbf{m}}_a, \overline{\mathbf{s}}_a)/\tau_g}}{\sum_{b=1}^{B} e^{\text{sim}(\overline{\mathbf{m}}_a, \overline{\mathbf{s}}_b)/\tau_g}}
        \bigg),
    \end{split}
\end{equation}
where $\tau_g$ is the global temperature. The two terms correspond to the
spectrum-to-molecule and molecule-to-spectrum directions, jointly anchoring
the joint embedding space by pulling matched pairs together against in-batch decoys.

Finally, PiFA is optimized end-to-end by minimizing the synergistic loss function, balancing global retrieval capability with physically guided fine-grained precision:
\begin{equation}
    \mathcal{L}_{{\rm PiFA}} = \lambda_g \mathcal{L}_{\rm global} + \lambda_l \mathcal{L}_{\rm local} + \lambda_f \mathcal{L}_{\rm frag}.
\end{equation}where $\lambda_g$, $\lambda_l$, and $\lambda_f$ are hyperparameters governing the strength of the physical constraints.
By jointly optimizing these terms, PiFA learns representations that are both globally coherent and locally grounded in the physics of fragmentation.

% PiFA
% & $\mathbf{17.41 \pm 0.22}$
% & $\mathbf{38.49 \pm 0.25}$
% & $\mathbf{61.69 \pm 1.45}$
% & $\mathbf{13.51 \pm 0.32}$
% & $\mathbf{35.88 \pm 0.77}$
% & $\mathbf{65.31 \pm 1.14}$ \\

\begin{table}[t]
\centering
\normalsize
\setlength{\tabcolsep}{6pt}
\caption{Ablation Study on different Strategies (\%).}
\vspace{-0.08in}
\begin{tabular}{@{}cccc ccc@{}}
\toprule
\multicolumn{4}{c}{\textbf{Strategy}} & \multicolumn{3}{c}{\textbf{Metrics}} \\
\cmidrule(r){1-4} \cmidrule(l){5-7}
\textbf{FA} & \textbf{GA} & \textbf{PI} & \textbf{PT} & \textbf{Hit @ 1} & \textbf{Hit @ 5} & \textbf{Hit @ 20} \\
\midrule
\multicolumn{7}{c}{\textit{By Mass}} \\
\checkmark & \ding{55} & \ding{55} & \checkmark & 0.40 & 2.64 & 8.53 \\
\checkmark & \ding{55} & \checkmark & \checkmark & 0.48 & 2.82 & 12.63 \\
\ding{55} & \checkmark & \ding{55} & \ding{55} & 1.36 & 5.38 & 18.33 \\
\checkmark & \checkmark & \checkmark & \ding{55} & 1.89 & 8.19 & 22.67 \\
\ding{55} & \checkmark & \ding{55} & \checkmark & 14.26 & 33.37 & 58.62 \\
\checkmark & \checkmark & \ding{55} & \checkmark & \underline{16.40} & \underline{38.14} & \underline{60.28} \\
\checkmark & \checkmark & \checkmark & \checkmark & \textbf{17.19} & \textbf{38.29} & \textbf{61.19} \\
\midrule
\multicolumn{7}{c}{\textit{By Formula}} \\
\checkmark & \ding{55} & \ding{55} & \checkmark & 3.91 & 13.78 & 35.42 \\
\checkmark & \ding{55} & \checkmark & \checkmark & 4.74 & 17.39 & 38.15 \\
\ding{55} & \checkmark & \ding{55} & \ding{55} & 4.65 & 13.51 & 29.05 \\
\checkmark & \checkmark & \checkmark & \ding{55} & 5.75 & 16.59 & 35.70 \\
\ding{55} & \checkmark & \ding{55} & \checkmark & 11.26 & 32.73 & 64.01 \\
\checkmark & \checkmark & \ding{55} & \checkmark & \underline{12.80} & \underline{34.81} & \textbf{64.56} \\
\checkmark & \checkmark & \checkmark & \checkmark & \textbf{13.87} & \textbf{35.00} & \underline{64.29} \\
\bottomrule
\end{tabular}
\label{tab:ablation}
\end{table}

\begin{figure}[t]
  \centering
   \includegraphics[width=1.0\linewidth]{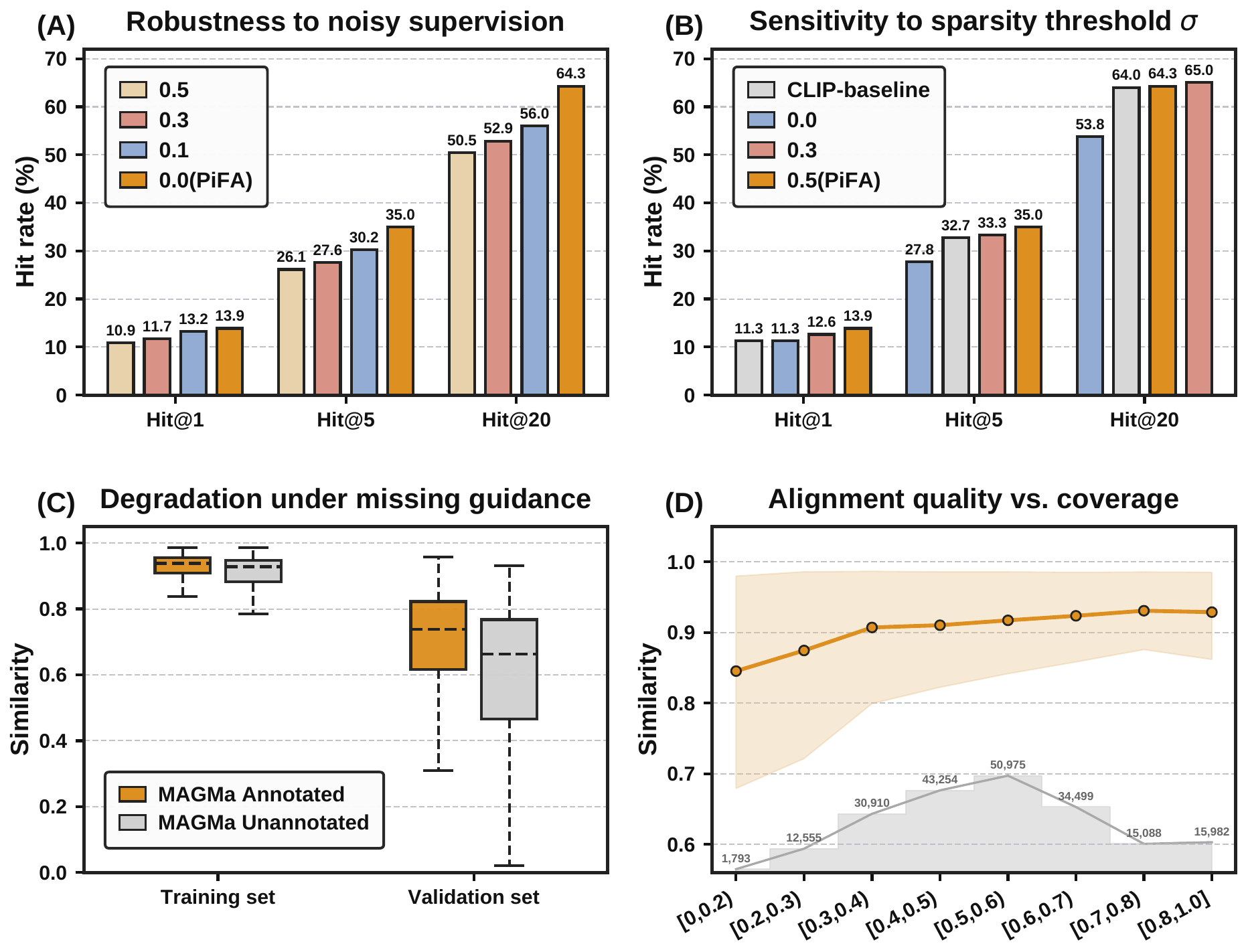}
   \caption{Robustness analysis of PiFA.}
   % \vspace{-2pt}
   \label{fig:robustness}
\end{figure}

\section{Experiments}
To verify the effectiveness of our proposed method, we perform extensive experiments to  answer the following research questions:
\begin{itemize}[leftmargin=*, topsep=2pt, partopsep=0pt]
\item \textbf{RQ1.} How effective is PiFA in molecular retrieval benchmarks?
\item \textbf{RQ2.} What impacts do the various components of PiFA have on its performance, and how robust is the framework under imperfect conditions?
\item \textbf{RQ3.} Is our proposed method applicable in other MS/MS identification tasks beyond small molecules?
\item \textbf{RQ4.} Has PiFA captured the physical fine-grained knowledge with insightful interpretations on mass spectra?
\end{itemize}

\subsection{Results on Molecule Retrieval Benchmark (RQ1)} 

We conduct a comprehensive evaluation of PiFA on MassSpecGym~\cite{bushuiev2024massspecgym}, a high-quality benchmark specifically designed for mass spectrometry-based molecular identification.

\textbf{Implementation Details.} Our framework is implemented in PyTorch. For the spectral encoder, we employ the pre-trained DreaMS model~\cite{bushuiev2025self}, a Transformer that processes spectra as unordered peak sets to extract chemically semantic features. For the molecular encoder, we utilize the Edge-augmented Graph Transformer (EGT)~\cite{hussain2022global,rao2025quadruple}, chosen for its explicit modeling of edge (bond) features. We optimize the model using Adam with a batch size of 256 for up to 100 epochs. The learning rate is initialized at $3 \times 10^{-4}$ with a 1,000-step warm-up, followed by a decay factor of 0.825 per epoch. Structurally, we freeze the DreaMS backbone for the first 3 epochs to stabilize the randomly initialized molecular encoder. The PiFA module is activated after 10 epochs. 
% , with the local alignment and auxiliary fragmentation loss weights set to 0.5 and 0.03, respectively.

\textbf{Baselines.}  We compare PiFA against a comprehensive suite of methods categorized into three groups: 
(1) Prediction-based Ranking: A Random lower bound, \textit{Fingerprint FFN}, and \textit{MIST}, which ranks candidates via cosine similarity of predicted fingerprints, and \textit{ESP}~\cite{li2024ensemble}, which ranks candidates by ensembling MLP- and
GNN-based forward spectrum predictors;
(2) Set-based Encoders: \textit{DeepSets} and \textit{DeepSets+Fourier}, which model spectra as permutation-invariant sets of peaks;
(3) Contrastive Alignment: \textit{CMSSP} and \textit{JESTR}, which employ dual-encoder architectures for global graph-spectrum alignment. 
Crucially, to isolate the contribution of our fine-grained physics constraint, we implement \textit{CLIP-baseline} that shares the identical backbone architecture with PiFA but is trained solely with a global contrastive loss.

\textbf{Performance Analysis.} As reported in Table~\ref{tab:benchmark}, PiFA consistently establishes state-of-the-art performance across all metrics. In the standard mass-constrained setting, PiFA achieves a Hit@1 of 17.19\%, surpassing the strongest contrastive baseline (JESTR) by a relative margin of 13.6\%. This advantage is particularly pronounced in the rigorous formula-constrained setting, where candidates share identical atomic compositions. Here, PiFA attains a Hit@1 of 13.87\%, significantly outperforming JESTR (11.85\%) and MIST (9.57\%) with relative improvements of 17.0\% and 44.9\%, respectively.

The substantial performance drop of fingerprint-based methods (e.g., MIST) in the formula-constrained setting exposes the limitation of using compressed molecular proxies, which fail to capture subtle structural variations. Conversely, the failure of set-based methods (e.g., DeepSets) underscores that ignoring physical fragmentation logic leads to poor structure elucidation. Most notably, while global contrastive methods like JESTR represent the strongest baseline, they suffer from a granularity mismatch, mapping structurally similar molecules to proximate points in the latent space without resolving their fine-grained differences.

Additionally, the direct comparison with the \textit{CLIP-baseline} isolates the specific contribution of our fine-grained objective and physical knowledge. Despite sharing identical backbone architectures, PiFA yields a relative improvement of 20.5\% in Hit@1 (17.19\% vs. 14.26\%) over the global-only approach. 
This substantial gap confirms that while global alignment can retrieve a coarse neighborhood, explicitly grounding spectral peaks in local substructures is indispensable for the high-precision resolution required to distinguish complex structural isomers.

% Additionally, direct comparison with the CLIP baseline isolates the contribution of our fine-grained objective and physical knowledge. With identical backbones, PiFA yields a 20.5\% relative Hit@1 improvement (17.19\% vs. 14.26\%) over global-only alignment. This gap confirms that while global alignment retrieves a coarse neighborhood, explicitly grounding spectral peaks in local substructures is indispensable for resolving complex structural isomers

To visually demonstrate the superior discriminative power of PiFA, we present a case study comparing our model against the leading fingerprint method (MIST) and the global-only CLIP baseline (Figure~\ref{fig:cases}). For structurally unambiguous instances (e.g., query 0071670), both MIST and the global-only baseline successfully retrieve the ground truth. However, performance diverges significantly in complex scenarios. While MIST falters when processing intricate scaffolds, and the global-only baseline fails to distinguish between structurally proximate isomers (e.g., queries 0214756 and 0222149), PiFA consistently identifies the correct structure, showcasing its robustness across degrees of structural complexity.

\begin{table}[t]
\centering
\caption{Identification numbers across three species at 1\% FDR.}
\label{tab:peptide}
\begin{tabular}{lccc}
\toprule
 & \textbf{\textit{C. elegans}} & \textbf{\textit{Human}} & \textbf{\textit{A. thaliana}} \\ 
\midrule
\multicolumn{4}{c}{PSMs} \\ 
\midrule
MaxQuant    & 109,408          & 323,870          & 409,357          \\
DeepSearch  & 116,234          & 327,269          & 425,913          \\
PiFA        & \textbf{121,741} & \textbf{335,801} & \textbf{428,186} \\ 
\midrule
\multicolumn{4}{c}{Unique Peptides} \\ 
\midrule
MaxQuant    & 26,392           & 89,798           & 92,586           \\
DeepSearch  & 28,178           & 103,454          & 97,604           \\
PiFA        & \textbf{29,005}  & \textbf{105,001} & \textbf{97,856}  \\ 
\bottomrule
\end{tabular}
\end{table}

\begin{figure}[t]
  \centering
   \includegraphics[width=1.0\linewidth]{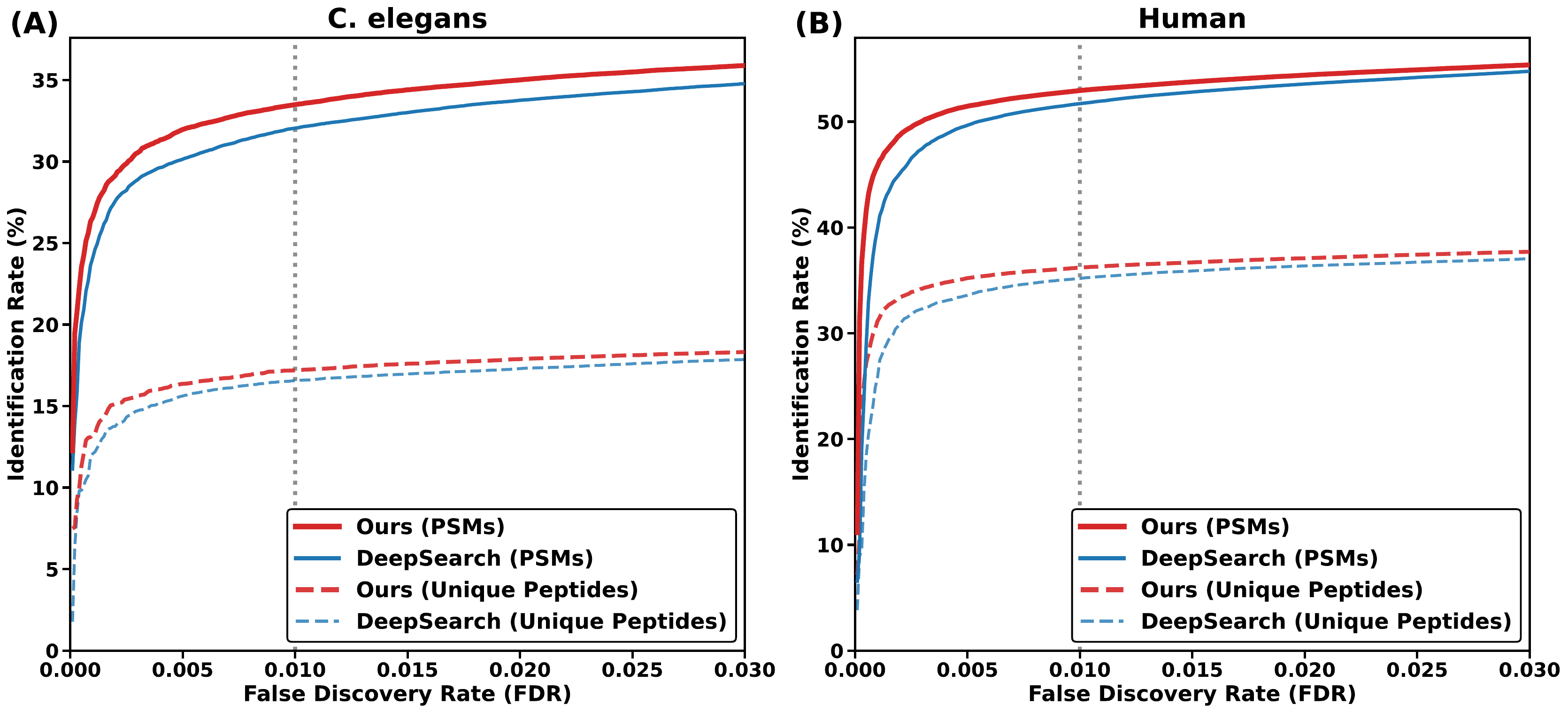}
   \caption{Identification rate of C. elegans and Human across different FDR thresholds.}
   \label{fig:fdr}
\end{figure}

\subsection{Ablation and Robustness Analysis (RQ2)}
\label{sec:ablation}

\textbf{Ablation study.} We conduct a comprehensive study on MassSpecGym to validate our design, examining the incremental contributions of the Global Alignment (GA), Fine-grained Alignment (FA), and Physics-Informed (PI) modules, as well as the effect of DreaMS Pre-Training (PT) (Table~\ref{tab:ablation}). Starting from the GA-only baseline (Hit$@$1 14.26\%), integrating FA yields a substantial leap to 16.40\% in the mass-constrained setting. 
Crucially, this gain arises under an identical backbone and parameter count and without any MAGMa supervision, which isolates the fine-grained alignment mechanism itself, rather than added supervision or capacity, as the causal source of improvement, confirming that holistic embeddings suffer from a granularity mismatch and that explicitly modeling local peak--substructure interactions recovers critical semantic detail. Data-driven FA alone is nonetheless insufficient: removing GA causes a catastrophic collapse, since GA supplies the macroscopic context that prevents the model from being misled by local noise—an effect most severe in the vast \textit{By Mass} search space. Adding the PI constraint then contributes a further, smaller increment on top (16.40 $\rightarrow$ 17.19 by mass; 12.80 $\rightarrow$ 13.87 by formula) with Hit@20 remaining comparable, showing that while learnable attention captures general correlations, the physical prior anchors it to chemically valid dissociation paths and filters out spurious ones. 
Finally, the PT ablation is conducted from the backbone side: trained entirely from scratch, PiFA retains its full margin (+23.7\% vs. +23.2\% Hit$@$1 by formula), confirming the improvement stems from the alignment objective itself, not from a pre-trained backbone.

\begin{figure*}[t]
  \centering
   \includegraphics[width=0.95\linewidth]{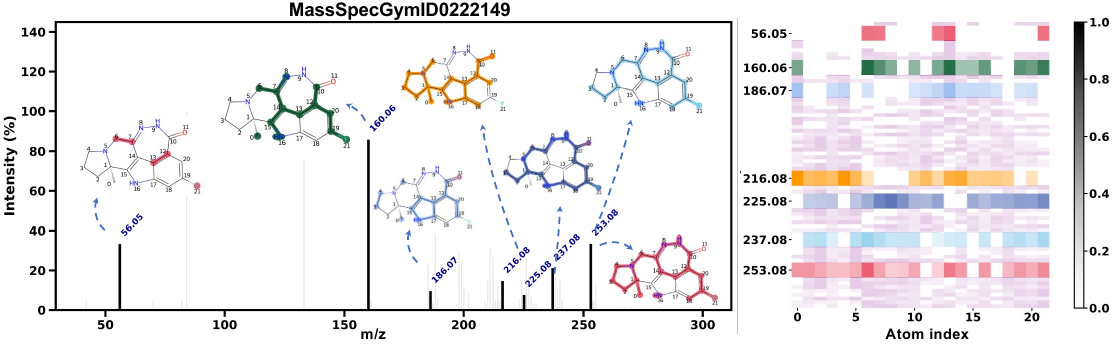}
   \caption{Qualitative analysis of Fine-Grained Peak-Fragment Alignment with similarity weights.}
   \label{fig:cases_fig}
\end{figure*}

\begin{figure*}[t]
  \centering
   \includegraphics[width=0.95\linewidth]{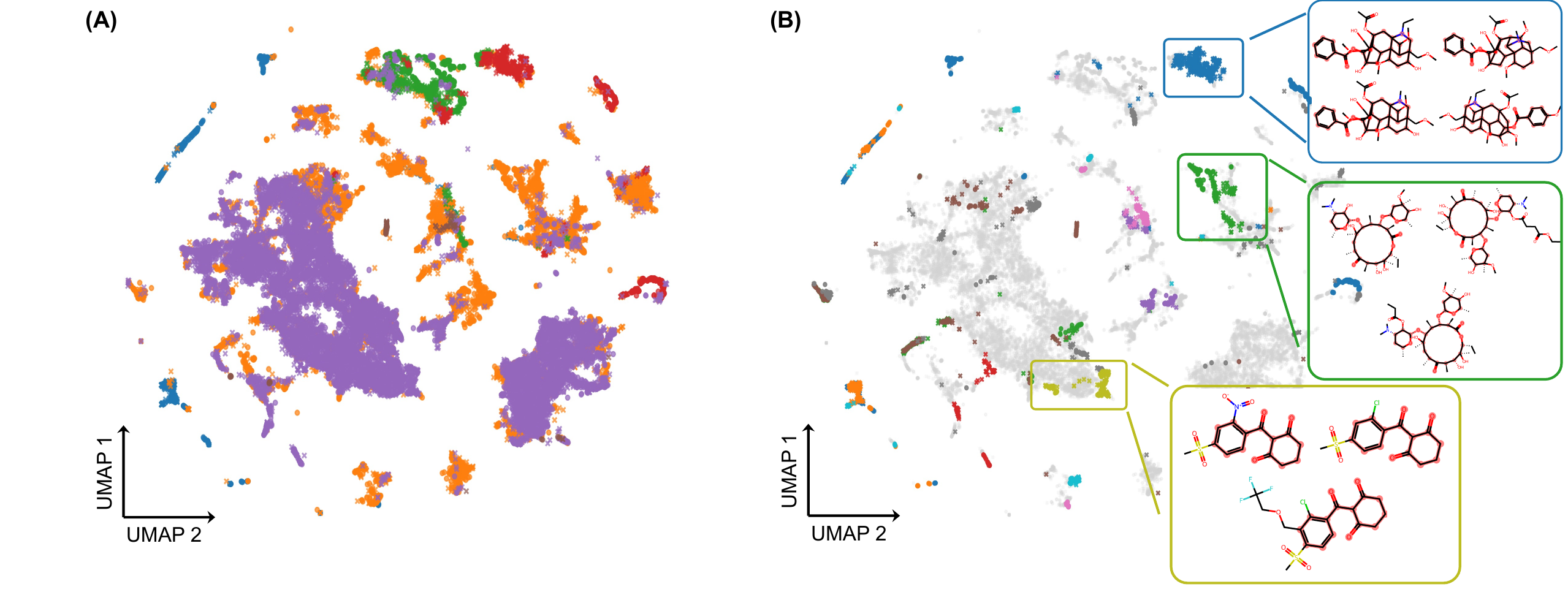}
   \caption{UMAP visualization of the learned joint spectrum-molecule embedding space. The embeddings are color-coded by (A) Morgan fingerprint clusters and (B) k-Nearest Neighbor (kNN) clusters of molecular scaffolds.}
   \label{fig:tsne}
\end{figure*}

\textbf{Robustness analysis.} We analyze robustness to imperfect physical supervision from two perspectives, stability and tolerance (Fig.~\ref{fig:robustness} and Appendix~\ref{app:robustness_data}). We first examine sensitivity to the sparsity threshold $\sigma$ (Fig.~\ref{fig:robustness}B). Sparsity is beneficial, while PiFA remains effective across the tested non-zero thresholds. Removing it ($\sigma=0$) drops
Hit@20 to $53.77$, below the global-only baseline, 
whereas performance remains stable for non-zero $\sigma$
(Hit@1 13.87 at 
$\sigma=0.5$ vs. 12.62 at $\sigma=0.3$).
We next assess how PiFA relies on—yet is not
tethered to—its physical prior. When reliable guidance is available it is
demonstrably beneficial: molecules with valid MAGMa supervision attain higher
spectrum--molecule similarity with lower variance 
(Fig.~\ref{fig:robustness}C, and Appendix Table~\ref{tab:magma_status}), and this quality improves steadily with fragment
coverage (Fig.~\ref{fig:robustness}D). Moreover, top-1 accuracy degrades smoothly rather than abruptly as the prior
is corrupted (13.87 $\rightarrow$ 10.90 at the highest noise level,
Fig.~\ref{fig:robustness}A), showing that fine-grained alignment survives both unreliable and missing supervision. These results indicate that PiFA treats physics as a corrigible prior—capitalizing on reliable guidance while still recovering transferable structural knowledge when supervision is noisy or absent. Further hyper-parameter studies appear in
Appendix~\ref{app:external}.

\subsection{Extension to Peptide Identification (RQ3)}
Beyond small molecules, we test how far PiFA's framework transfers by extending it to peptide identification. Although conceptually analogous to molecular retrieval, proteomics substitutes biological
sequences for molecular graphs and is governed by an entirely different
fragmentation regime ($b$- and $y$-ions). Experiments show that
PiFA applies successfully to peptide identification tasks,
indicating the potential of the paradigm beyond a fragmentation regime.

\textbf{Experimental Setup and Baselines.} We benchmark on three proteome-wide
datasets: \textit{C. elegans}, \textit{Human}, and \textit{A. thaliana}.
Following the protocol of recent work~\cite{yu2025towards}, raw MS/MS spectra are
processed with ThermoRawFileParser~\cite{hulstaert2019thermorawfileparser} using native peak picking, and searches are
conducted against UniProtKB reference proteomes with common contaminants. We compare PiFA against MaxQuant~\cite{cox2008maxquant} and DeepSearch~\cite{yu2025towards}, reporting \textit{Unique Peptides} and
\textit{Peptide-Spectrum Matches} (PSMs) at a strict 1\% FDR.

\textbf{Performance Analysis.} As summarized in Table~\ref{tab:peptide}, PiFA
consistently outperforms DeepSearch across all species, improving identified
peptides by 1.6\% and PSMs by 2.6\% on average at the 1\% FDR threshold. This advantage is most pronounced in absolute terms on the \textit{Human} dataset, where a dense search space and high spectral noise make global features ambiguous: PiFA recovers 335,801 PSMs against the baseline's 327,269, indicating that
explicitly supervising peak-fragment correspondences helps separate correct
sequences from high-scoring decoys.
We further examine identification sensitivity across FDR thresholds via the
identification rate vs. FDR (Figure~\ref{fig:fdr}). PiFA's curve consistently lies above
DeepSearch at any given error rate, and the gap widens in the ultra-low FDR
regime ($<0.1\%$). This shows that our alignment-based optimization is especially
effective at rescuing high-confidence identifications that purely data-driven
models miss for lack of explicit structural verification—showing that the paradigm's benefit extends to proteomics.

\subsection{Analysis and Visualization (RQ4)}
While the quantitative results demonstrate PiFA's retrieval superiority, it is critical to verify whether these gains stem from genuine physical understanding or mere statistical overfitting. To address RQ4, we provide a qualitative interpretation through a detailed case study and a topological analysis of the joint embedding space.

\textbf{Case Study on Fine-grained Alignment.} To validate the model's explainability, we explicitly visualize the alignment attention matrix, which acts as a proxy for the model's "chemical reasoning." As illustrated in Figure~\ref{fig:cases_fig}, PiFA successfully establishes interpretable correspondences between spectral peaks and their plausible fragment substructures.
Specifically, for the query \textit{MassSpecGymID0222149}, PiFA accurately aligns the low-mass peak at $m/z$ 56.05 with the pyrrolidine moiety, while mid-range signals such as $m/z$ 160.06 and 186.07 are mapped to the tricyclic aromatic cores that constitute the molecule's fundamental skeleton. As the mass-to-charge ratio increases, the model dynamically shifts its focus to higher-order complexity, notably identifying the near-complete molecular scaffold at $m/z$ 253.08. This distinct activation pattern confirms that PiFA effectively "reads" the fragmentation rules inherent to mass spectrometry, verifying that the physical constraints successfully guide the model away from spurious correlations.

\textbf{Joint Embedding Space Visualization.} To verify that the model preserves
structural semantics within the learned latent space, we visualize the joint
embedding via UMAP~\cite{mcinnes2018umap} from two complementary perspectives.
Colored by molecular fingerprints (Fig.~\ref{fig:tsne}A), the embeddings form well-separated, cohesive clusters rather than a diffuse cloud, indicating that the learned space respects macroscopic chemical regularities. Colored by structural KNN neighbors (Fig.~\ref{fig:tsne}B), the embeddings of molecules sharing a common scaffold fall into tightly grouped regions, so that structural hierarchy is preserved beyond coarse-grained matching.

\section{Conclusion}
In this work, we introduced Physics-Informed Fine-Grained Alignment (PiFA), a framework that resolves the critical granularity mismatch in mass spectrometry analysis by explicitly grounding representation learning in physical fragmentation evidence. By guiding fine-grained alignment between spectral peaks and causal molecular substructures, PiFA establishes new state-of-the-art performance on the MassSpecGym benchmark, demonstrating superior discriminative power against structural isomers compared to holistic embedding paradigms. 
% Furthermore, its extension to peptide identification shows that the paradigm carries over to a fragmentation regime governed by different physics, pointing toward a unified, interpretable treatment of cross-domain spectral data.
Furthermore, its extension to peptide identification shows that the paradigm carries over to a fragmentation regime governed by different physics, suggesting a promising direction for interpretable alignment across MS/MS tasks.
Beyond retrieval, we posit that the structurally-aware embeddings learned by PiFA provide a robust latent space. These encoders serve as a potent catalyst for advanced applications, including controllable molecule generation and forward mass spectrum prediction.

%%
%% The acknowledgments section is defined using the "acks" environment
%% (and NOT an unnumbered section). This ensures the proper
%% identification of the section in the article metadata, and the
%% consistent spelling of the heading.
\begin{acks}
This study has been supported by Shenzhen Medical Research Fund [C2403001], the Guangdong Province Key Laboratory of Computational Science at the Sun Yat-sen University [2026B1212170047], the National Natural Science Foundation of China [62502553], the Prevention and Control of Emerging and Major Infectious Diseases-National Science and Technology Major Project [2026ZD01999704], the Guangdong Basic and Applied Basic Research Foundation [2026A 1515012792, 2025A1515060011], and the Major Project of Guangzhou National Laboratory [SRPG22-001].
\end{acks}

% \section*{Ethics and Privacy Statement}

% This section of your ACM work should discuss the potential societal
% risks that might result from its publication; two to three sentences
% related to the findings of your study, or new advancements made
% possible by their developed methods. The privacy and ethics statement
% should clearly address the broader impacts of their work as it relates
% to the authors' interpretation of privacy, fairness, safety, human
% rights, data sovereignty, or future misuse and any benefit/risk
% trade-off resulting from this research. We acknowledge that some
% papers may have minimal societal risks beyond those considered by
% institutional review boards, and the dimensions considered by any
% review of the user study design or dataset licenses could be provided
% in this statement.

%%
%% The next two lines define the bibliography style to be used, and
%% the bibliography file.
\bibliographystyle{ACM-Reference-Format}
\bibliography{sample-base}

%%
%% If your work has an appendix, this is the place to put it.
\appendix

\section{Model Architecture}
\subsection{Backbone Models for Molecular Retrieval}

\textbf{Spectrum Encoder.} We use DreaMS~\cite{bushuiev2025self}, a 7-layer Transformer operating on unordered peak sets with Graphormer-inspired attention that encodes Fourier-based $m/z$ differences to capture isotopic patterns. Peaks are tokenized via learnable intensity embeddings, sinusoidal Fourier $m/z$ features, and a prepended precursor token. Pre-trained on GeMS via Masked Peak Prediction (MPP), DreaMS provides chemically informative spectral representations.

\textbf{Molecule Encoder.} We adopt the Edge-augmented Graph Transformer (EGT)~\cite{hussain2022global}, which explicitly evolves dedicated edge channels (e.g., bond order and spatial distance) alongside node features. This enables learning bond-specific fragility patterns central to fragmentation, while global self-attention captures long-range electronic effects and rearrangements needed to distinguish structural isomers.

\subsection{Backbone Models for Peptide Identification}
We adopt DeepSearch~\cite{yu2025towards}, a contrastive Transformer encoder--decoder comprising a PeakEncoder (for discretized peak sets) and a Multimodal Peptide Decoder (for amino acid sequences). By projecting spectra and peptides into a shared latent space for global alignment, DeepSearch provides a strong foundation upon which our Peak-Fragment Alignment module resolves fine-grained correspondences.

\section{Additional Analysis}
\subsection{Hyper-parameter and Efficiency Analysis}
\label{app:external}

\textbf{Activation Epoch.}
PiFA uses a progressive curriculum, activating fine-grained and physics-informed objectives only after global embeddings stabilize; premature activation injects noisy gradients into an unstructured space. As shown in Table~\ref{tab:activation}, activating all losses at epoch $0$ drops formula-constrained Hit@1 from $13.87$ to $10.90$ ($-21.4\%$ relative), while deferring activation recovers performance monotonically, peaking at epoch $10$. Even at epoch $5$, Hit@20 falls from $64.29$ to $55.01$, confirming that early fine-grained constraints distort global retrieval neighborhoods.

\begin{table}[h]
\centering
\normalsize
\setlength{\tabcolsep}{8pt}
\caption{Effect of the fine-grained alignment activation epoch under the
formula-constrained setting (\%). }
\vspace{-0.08in}
\begin{tabular}{@{}c ccc@{}}
\toprule
\textbf{Activation Epoch} & \textbf{Hit @ 1} & \textbf{Hit @ 5} & \textbf{Hit @ 20} \\
\midrule
$0$          & 10.90 & 25.04 & 50.87 \\
$5$          & 13.33 & 30.15 & 55.01 \\
$10$ (PiFA)  & \textbf{13.87} & \textbf{35.00} & \textbf{64.29} \\
\bottomrule
\end{tabular}
\label{tab:activation}
\end{table}

\begin{table}[t]
\centering
\normalsize
\caption{Inference efficiency analysis of PiFA}
\vspace{-0.08in}
\begin{tabular}{lcc}
\toprule
Phase & CLIP-baseline (ms) & PiFA (ms) \\
\midrule
Spectrum encoding  & 95.39 $\pm$ 6.54 & 95.37 $\pm$ 6.38 \\
Molecule encoding  & 24.13 $\pm$ 7.06 & 23.97 $\pm$ 7.40 \\
Global similarity  & \phantom{0}0.05 & \phantom{0}0.09 \\
Ranking            & \phantom{0}0.14 & \phantom{0}0.19 \\
\midrule
Total              & 119.71 & 119.62 \\
\bottomrule
\end{tabular}
\label{tab:efficiency}
\end{table}

\textbf{Inference Efficiency and Scalability.}
Because fine-grained objectives are strictly training-only, inference relies solely on global dual-encoder similarity---matching standard contrastive models in parameter count, peak memory ($5{,}210$\,MB), and avoiding any $\mathcal{O}(N_{peaks}\!\times\!N_{atoms})$ retrieval overhead. Benchmarked on a single RTX 4090 ($100$ queries $\times\,3$ repeats, batch size $1$, $256$ candidates, $5$ warm-up iterations excluded), PiFA differs from the baseline by only $0.1$\,ms per query, with the two encoders accounting for $99.8\%$ of runtime (Table~\ref{tab:efficiency}). Pre-computing query-independent molecular embeddings offline further reduces per-query latency to $95.6$\,ms, leaving a sub-linear approximate nearest-neighbor lookup.

% \textbf{Inference Efficiency and Scalability.}
% A common concern for fine-grained cross-modal frameworks is that dense
% peak--atom interactions impose a prohibitive retrieval cost. This does not
% apply to PiFA: both fine-grained objectives shape the encoders only
% \emph{during training}, whereas retrieval scores candidates by global
% similarity alone. At inference PiFA is therefore the
% same dual-encoder search as a standard contrastive model---identical parameter
% count, identical peak memory ($5{,}210$\,MB), and no
% $\mathcal{O}(N_{peaks}\!\times\!N_{atoms})$ term on the retrieval path. We
% verify this on a single RTX 4090 over $100$ test queries $\times\,3$ repeats
% (batch size $1$, $256$ candidates per query, $5$ warm-up iterations excluded,
% timed with \texttt{torch.cuda.Event}): the two models differ by $0.1$\,ms per
% query, within run-to-run variation, and the two encoders account for $99.8\%$
% of the cost (Table~\ref{tab:efficiency}). Molecular embeddings are moreover
% query-independent and pre-computed offline, which removes the
% molecule-encoding term and reduces per-query cost to $95.6$\,ms, leaving an
% approximate nearest-neighbor lookup whose cost grows sub-linearly in library
% size. PiFA thus retains the deployment profile of global contrastive retrieval
% while delivering fine-grained discriminative power.

\textbf{Loss Weight Sensitivity.}
We further evaluate the sensitivity of PiFA to the loss weights ($\lambda_g / \lambda_l / \lambda_f$) under the formula-constrained setting (single seed) in Table~\ref{tab:loss_weights}.

\begin{table}[h]
\centering
\caption{Sensitivity analysis (\%) of loss weights under the formula-constrained setting.}
\label{tab:loss_weights}
\begin{tabular}{lccc}
\toprule
Configuration & GA / FA / PI & Hit @ 1 & Hit @ 5 \\
\midrule
Default & 1 / 0.5 / 0.03 & \textbf{13.87} & 35.00 \\
Lower global & 0.5 / 0.5 / 0.03 & 12.88 & 35.41 \\
Higher global & 2 / 0.5 / 0.03 & 12.62 & 34.54 \\
Lower local & 1 / 0.25 / 0.03 & 13.34 & \textbf{35.98} \\
Higher local & 1 / 1 / 0.03 & 12.77 & 35.84 \\
Higher PI & 1 / 0.5 / 0.05 & 13.11 & 34.58 \\
Higher PI & 1 / 0.5 / 0.1 & 12.36 & 35.41 \\
\bottomrule
\end{tabular}
\end{table}

\subsection{Robustness Numerical Details}
\label{app:robustness_data}

To substantiate Section~\ref{sec:ablation}, we evaluate spectrum--molecule cosine similarity by MAGMa annotation availability and fragment coverage. In Table~\ref{tab:magma_status}, annotated molecules achieve higher mean similarity and lower variance than unannotated ones ($0.9346$ vs.\ $0.9280$ on training; $0.6976$ vs.\ $0.6057$ on validation), with unannotated pairs showing graceful degradation rather than collapse.

Across fragment coverage strata (Table~\ref{tab:coverage}), mean similarity increases nearly monotonically from $0.8453$ at $[0,0.2)$ to $0.9308$ at $[0.7,0.8)$, while standard deviation drops from $0.1661$ to $0.0550$. Even at the lowest coverage, similarity remains above $0.84$, confirming transferable structural alignment without reliance on dense supervision.

\begin{table}[t]
\centering
\caption{Spectrum--molecule similarity by MAGMa annotation status
(cf.\ Fig.~\ref{fig:robustness}C).}
\label{tab:magma_status}
\begin{tabular}{@{}llccc@{}}
\toprule
Split & MAGMa Status & \# Samples & Mean & Std \\
\midrule
\multirow{2}{*}{Training}
 & Annotated   & $187{,}180$ & $\mathbf{0.9346}$ & $0.0322$ \\
 & Unannotated & $6{,}939$   & $0.9280$ & $0.0348$ \\
\midrule
\multirow{2}{*}{Validation}
 & Annotated   & $17{,}876$ & $\mathbf{0.6976}$ & $0.1709$ \\
 & Unannotated & $1{,}553$  & $0.6057$ & $0.2139$ \\
\bottomrule
\end{tabular}
\end{table}

\begin{table}[t]
\centering
\caption{Spectrum--molecule similarity by fragment coverage, pooled across the training and validation splits (cf. Fig.~\ref{fig:robustness}D).}
\label{tab:coverage}
\begin{tabular}{@{}lccc@{}}
\toprule
Fragment Coverage & \# Samples & Mean & Std \\
\midrule
$[0.0,\,0.2)$ & $1{,}793$  & $0.8453$ & $0.1661$ \\
$[0.2,\,0.3)$ & $12{,}555$ & $0.8745$ & $0.1531$ \\
$[0.3,\,0.4)$ & $30{,}910$ & $0.9071$ & $0.1078$ \\
$[0.4,\,0.5)$ & $43{,}254$ & $0.9103$ & $0.0879$ \\
$[0.5,\,0.6)$ & $50{,}975$ & $0.9172$ & $0.0755$ \\
$[0.6,\,0.7)$ & $34{,}499$ & $0.9236$ & $0.0653$ \\
$[0.7,\,0.8)$ & $15{,}088$ & $0.9308$ & $0.0550$ \\
$[0.8,\,1.0]$ & $15{,}982$ & $0.9288$ & $0.0670$ \\
\bottomrule
\end{tabular}
\end{table}

\subsection{Quantitative Validation of Peak-Fragment Alignment}
To quantitatively validate peak-specific substructure alignment, we perform a peak-swap test on the MassSpecGym validation split (219,458 annotated peaks across 17,402 spectra and 3,166 molecules), comparing each peak's atom-localization IoU against its MAGMa fragment mask with the mean IoU of 20 random other peaks from the same spectrum. As shown in Table~\ref{tab:peak_swap}, PiFA achieves a substantially larger matched-over-swapped IoU margin (+0.403 vs.\ +0.161 for CLIP-baseline), confirming stronger peak-specific correspondence beyond global alignment.

\begin{table}[h]
\centering
\caption{Peak-swap atom-localization IoU validation on the MassSpecGym validation set.}
\label{tab:peak_swap}
\begin{tabular}{lc}
\toprule
Model & Matched $-$ Swapped IoU \\
\midrule
CLIP-baseline & +0.161 \\
PiFA & \textbf{+0.403} \\
\bottomrule
\end{tabular}
\end{table}

\subsection{Retrieval under Missing Annotations}
Table~\ref{tab:magma_retrieval} compares PiFA against global-plus-local alignment without MAGMa supervision (GA+FA w/o MAGMa) on held-out queries stratified by MAGMa annotation status under the
formula-constrained setting, showing consistent gains on both scorable and unscorable subsets. Note that the GA+FA w/o MAGMa checkpoint evaluated here differs from that in Table~\ref{tab:ablation} due to a different random seed.

% \subsection{Alignment Visualization Comparison}
% \label{app:alignment_vis}

% Figure~\ref{fig:pifa_baseline_case} compares the learned peak--atom alignment weights of the best-performing alignment baseline (GA+LA w/o MAGMa) and PiFA on the case study from Figure~7. Without physical fragmentation supervision, the baseline collapses to nearly identical atomic distributions across different spectral peaks (A), whereas PiFA learns distinct, peak-specific alignment patterns corresponding to individual fragment ions (B).
\subsection{Embedding Space Visualization Comparison}
\label{app:umap_comparison}

\begin{figure}[h]
\centering
\includegraphics[width=\linewidth]{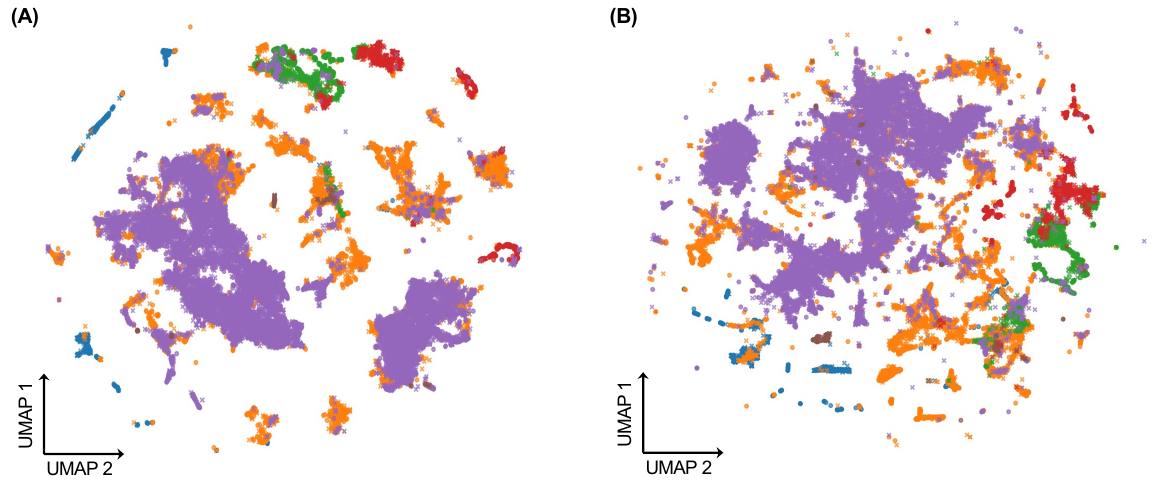}
\caption{UMAP visualization of the learned embedding spaces for (A) PiFA and (B) CLIP-baseline, corresponding to Figure~\ref{fig:tsne}.}
\label{fig:umap_comparison}
\end{figure}

Figure~\ref{fig:umap_comparison} compares the UMAP visualizations of the learned embedding spaces for PiFA (A) and the CLIP-baseline (B), complementing Figure~\ref{fig:tsne}. PiFA forms tighter, more clearly separated clusters across distinct classes, whereas the CLIP-baseline exhibits more diffuse and overlapping distributions, confirming that fine-grained physical alignment yields a more discriminative latent space.

% \begin{figure}[h]
% \centering
% \includegraphics[width=\linewidth]{figure/pifa-baseline-case.pdf}
% \caption{Alignment maps for (A) the CLIP-baseline and (B) PiFA on the case study in Figure~7. Rows denote spectral peaks ($m/z$) and columns denote atom indices.}
% \label{fig:pifa_baseline_case}
% \end{figure}

\begin{table}[h]
\centering
\caption{Held-out retrieval performance stratified by MAGMa annotation status on identical query subsets.}
\label{tab:magma_retrieval}
\begin{tabular}{lccc}
\toprule
MAGMa Status & Spectra & Model & Hit@1 (\%) \\
\midrule
\multirow{2}{*}{Scorable} & \multirow{2}{*}{14,853} & PiFA & \textbf{13.39} \\
 & & GA+FA w/o MAGMa & 12.89 \\
\midrule
\multirow{2}{*}{Unscorable} & \multirow{2}{*}{2,703} & PiFA & \textbf{16.54} \\
 & & GA+FA w/o MAGMa & 13.98 \\
\bottomrule
\end{tabular}
\end{table}

\section{Experimental Details for Molecular Retrieval Tasks}

\subsection{MAGMa Settings}
\label{magma_settings}

To provide physical supervision for our Peak-Fragment Alignment module, we utilize \textbf{MAGMa}~\cite{magma} to generate simulated fragmentation trees. MAGMa performs systematic \textit{in silico} fragmentation of training molecules and aligns the resulting substructures to observed spectral peaks.

% \textbf{Configuration.} We configure the fragmentation engine with a maximum recursion depth of 3 and allow up to 6 bond cleavages to ensure a comprehensive coverage of plausible substructures while maintaining tractability. For spectral alignment, we preprocess raw MS/MS spectra by retaining the top-50 most intense peaks to focus on dominant ions. Substructures are matched to these peaks using a strict mass tolerance of 20 ppm, accounting for precursor adduct types to adjust theoretical masses. The resulting atom-level binary masks of the matched fragments serve as the supervision targets for our coverage loss $\mathcal{L}_{\rm frag}$, grounding the model's attention weights in physically valid fragmentation pathways.
\textbf{Configuration.} We configure the fragmentation engine with a maximum recursion depth of 3 and up to 6 bond cleavages. Raw MS/MS spectra are filtered to the top-50 most intense peaks, to which candidate substructures are matched within a 20~ppm mass tolerance after adjusting theoretical masses for precursor adducts. The resulting atom-level binary masks serve as supervision targets for $\mathcal{L}_{\rm frag}$.

\subsection{Training Details}
\textbf{Training Data.} We evaluate on MassSpecGym~\cite{bushuiev2024massspecgym} using its standard Maximum Common Edge Subgraph (MCES) split, which enforces structural separation across splits to prevent scaffold leakage and test out-of-distribution generalization (Table~\ref{tab:massspecgym_stats}).

\begin{table}[h]
\centering
\caption{Data Statistics of MassSpecGym}
\label{tab:massspecgym_stats}
\begin{tabular}{lcc}
\toprule
 Split & \# Spectra & \# Molecules \\ 
\midrule
Training    & 194,119          & 25,046         \\
Validation  & 19,429          & 3,386           \\
Test        & 17,556         & 3,170            \\ 
\bottomrule
\end{tabular}
\end{table}

% \textbf{Training.} We implemented the framework in PyTorch and optimized it using the Adam algorithm with a batch size of 256 for a maximum of 100 epochs. The learning rate was initialized at $3 \times 10^{-4}$ and decayed by a factor of 0.825 per epoch following a 1,000-step warm-up phase. To mitigate overfitting, we applied a weight decay of $1 \times 10^{-5}$, a dropout rate of 0.1, and employed early stopping with a patience of 20 epochs based on validation metrics. The pre-trained DreaMS spectral backbone was frozen for the initial 3 epochs to allow the randomly initialized molecular encoder to adapt to the spectral feature space without destabilizing the pre-trained representations. Furthermore, to prioritize the learning of global semantic correspondences before enforcing strict physical constraints, our PiFA module was activated only after 10 epochs. During this phase, the weight for the local alignment contrastive loss is set to 0.5 and the auxiliary fragmentation supervision is 0.2, respectively.

\textbf{Searching Details.} Retrieval uses the benchmark's official candidate pools (up to 256 candidates per query; Table~\ref{tab:retrieval_msg}), drawn from 1M and 4M biologically relevant subsets and full PubChem. Decoys are filtered by a 10~ppm monoisotopic mass tolerance (mass-constrained) or exact molecular formula match (formula-constrained).
\begin{table}[ht]
\centering
\caption{Retrieval Candidates Details on MassSpecGym.}
\label{tab:retrieval_msg}
\begin{tabular*}{\linewidth}{l@{\extracolsep{\fill}}cccc}
\toprule
Type & \begin{tabular}[c]{@{}c@{}}Max \# of\\ candidates\end{tabular} & \begin{tabular}[c]{@{}c@{}}Avg \# of\\ candidates\end{tabular} & \begin{tabular}[c]{@{}c@{}}Total \# of\\ candidates\end{tabular} \\ 
\midrule
By Mass          & 256 & 251.43 & 4,414,037 \\
By Formula       & 256 & 165.61 & 2,907,395 \\ 
\bottomrule
\end{tabular*}
\end{table}

\section{Experimental Details for Peptide Identification}
\subsection{Training Details}
\textbf{Training Data.} Following DeepSearch~\cite{yu2025towards}, we train on the MassIVE-KB v.2 HCD spectrum library~\cite{wang2018assembling}. We retain unmodified peptides composed of the 20 canonical amino acids (6--32 residues) with precursor charge states from +2 to +4, and keep only the top-512 most intense peaks within $m/z \le 2{,}000$. Partitioning the corpus 9:1 into training and validation sets by unique peptide sequences to prevent data leakage yields 18,348,186 training PSMs across 919,135 unique peptides (Table~\ref{tab:pep_training}).

\begin{table}[h]
\centering
\caption{Data Statistics of Peptide Identification Tasks.}
\label{tab:pep_training}
\begin{tabular*}{\linewidth}{l@{\extracolsep{\fill}}ccc}
\toprule
Split & \# Spectra & \# Peptides & \# PSMs \\
\midrule
Training    & 18,345,086 & 919,135 & 18,348,186 \\
Validation  & 2,182,816 & 107,885 & 2,183,191 \\
\bottomrule
\end{tabular*}
\end{table}

\begin{table}[h]
\centering
\caption{Search space on different species.}
\label{tab:pep_retrieve}
\begin{tabular*}{\linewidth}{l@{\extracolsep{\fill}}cccc}
\toprule
Type & \textbf{\textit{C. elegans}} & \textbf{\textit{Human}} & \textbf{\textit{A. thaliana}} \\ 
\midrule
Spectra         & 596,418  & 912,238 & 954,073 \\
Protein Sequences       & 28,503  & 105,719 & 41,597\\ 
\bottomrule
\end{tabular*}
\end{table}

\textbf{Training Implementation.} We use a 20-layer Spectrum Encoder and a 20-layer Peptide Decoder (10 unimodal, 10 multimodal; hidden dimension 1,024), trained with AdamW, a cosine schedule (peak LR $3 \times 10^{-4}$), 30-step gradient accumulation (effective batch size 7,680), and mass-anchored negative sampling~\cite{yu2025towards}. Under a progressive curriculum, we train with global alignment for 8 epochs before activating fine-grained alignment and peak masking.

% \subsection{Search Details}

% \textbf{Data Searching Sources.} To construct the reference databases for peptide identification, we downloaded proteome sequences for three distinct species from UniProt. The specific IDs used are: \textit{Homo sapiens} (Human, UP000005640), \textit{Arabidopsis thaliana} (Mouse-ear cress, UP000006548), and \textit{Caenorhabditis elegans} (Roundworm, UP000001940). Details of the search space across three species are shown in Table~\ref{tab:pep_retrieve}. 
% For experimental evaluation, we retrieved public raw mass spectrometry data from the ProteomeXchange repository. To ensure robust performance verification across distinct biological domains, we employed three representative benchmarks: PXD001468 (\textit{H.~sapiens}), PXD012708 (\textit{A.~thaliana}), and PXD001364 (\textit{C.~elegans}). Collectively, these datasets provide a diverse benchmark spanning mammalian, plant, and invertebrate proteomes.

% \textbf{Data Preparation.} Raw files were centroided and converted to mzML via ThermoRawFileParser~\cite{hulstaert2019thermorawfileparser}, discarding spectra with fewer than 64 peaks. Reference proteomes were augmented with common contaminants and target-reverse decoys~\cite{elias2007target} for FDR estimation, then digested \textit{in silico} using Lys-C for \textit{C.~elegans} and trypsin for the other species. Candidate peptides were restricted to 7--32 residues, neutral masses of 500--5,000\,Da, and at most two missed cleavages.

\subsection{Search Details}
\textbf{Data Sources.} Reference proteomes were obtained from UniProt for \textit{H.~sapiens} (UP000005640), \textit{A.~thaliana} (UP000006548), and \textit{C.~elegans} (UP000001940) (Table~\ref{tab:pep_retrieve}), with corresponding ProteomeXchange evaluation benchmarks PXD001468, PXD012708, and PXD001364.

\textbf{Data Preparation.} Raw files were centroided to mzML via ThermoRawFileParser~\cite{hulstaert2019thermorawfileparser}, discarding spectra with $<64$ peaks. Proteomes were augmented with contaminants and target-reverse decoys~\cite{elias2007target} for FDR estimation, then digested \textit{in silico} (Lys-C for \textit{C.~elegans}; trypsin otherwise) into candidates of 7--32 residues, 500--5,000\,Da neutral mass, and $\le 2$ missed cleavages.

\end{document}